\documentclass[10pt,a4paper,twocolumn]{article}
\usepackage[margin=0.7in,columnsep=0.25in]{geometry}
\usepackage{mathptmx}
\usepackage{graphicx}
\usepackage{url}
\usepackage{booktabs}
\usepackage{multirow}
\usepackage{array}
\usepackage{tabularx}
\usepackage{subcaption}
\usepackage{amsmath,amssymb}
\usepackage{microtype}
\usepackage[colorlinks=true,linkcolor=black,citecolor=black,urlcolor=black]{hyperref}

\title{\bfseries Beyond DeepLOB: Novel Deep Learning Architectures for Mid-Price Prediction of Limit Order Book}
\author{Sreraman Muralidharan\textsuperscript{1}\\[2pt]
{\small\textsuperscript{1}Wells Fargo, New York, NY, USA}}
\date{}

\begin{document}
\twocolumn[%
\maketitle
\begin{abstract}
The  Prediction of short-term mid-price movements from the limit order book (LOB) data is a central problem in market microstructure. DeepLOB, a widely used reference architecture processes LOB features through a shared convolutional pathway, without separate normalization of price and volume information, explicit conditioning on the instantaneous market state, or attention-based temporal aggregation. This paper investigates three novel architectures, each targeting one of these characteristics. Price volume separated LOB (PVSLOB) separates price, volume and derived features into independent streams with stream-specific normalization. Volatility gated LOB (VGLOB) conditions the learned representation on bid--ask spread and order book imbalance through feature-wise linear modulation. Sparse attention LOB (SAL) introduces sparse self-attention between the DeepLOB backbone and its recurrent layer. All models are evaluated on the Fi-2010 dataset under a common protocol using seven training days, a three-day test set, prediction horizons of 10, 50 and 100 events, and three random seeds. We identify the models that perform the best across the three horizons. PVSLOB achieves the highest Macro-F1 of $92.41 \pm 0.12$ at the 100-event horizon, compared with $89.18 \pm 0.94$ for the baseline, while VGLOB achieves the largest improvement at the 10-event horizon.
\end{abstract}
\vspace{10pt}
]

\section{Introduction}
\label{sec:intro}

Electronic financial markets operate primarily through limit order books (LOBs), which record outstanding buy and sell orders across multiple price levels. As orders are submitted, canceled or executed, the book evolves continuously, and the mid-price, defined as the average of the best bid and best ask, changes with it. Predicting the short-term direction of mid-price movements is a central problem in quantitative finance, with applications in market making, algorithmic execution, and short-horizon trading strategies~\cite{avellaneda2008,gould2013lob,cont2010stochastic,cartea2018signals}. A single LOB snapshot contains the ten best bid and ask price--volume pairs, giving 40 raw features per observation, and the predictive information is distributed across price levels, order volumes, and their interactions, as well as their evolution over time.

The problem is difficult for several reasons. At short horizons, mid-price changes are driven by individual order-flow events at the best bid and ask, and the predictive signal in these events is weak relative to microstructure noise arising from bid--ask bounce, discrete price ticks, and the large volume of cancelation that never result in trades. The book is also high-dimensional and strongly non-stationary: its statistical properties shift with trading intensity, volatility, and time of day, and the events from which it is built arrive irregularly in time rather than at fixed intervals. Most of the time the mid-price does not move at all, so directional changes are comparatively rare and short-lived, and any regularity that does emerge is competed away quickly as other participants react to the same information. A successful model must therefore extract a faint, transient signal from a long, noisy and highly imbalanced sequence of events.

Machine learning approaches to this problem have been developed in stages~\cite{dixon2018sequence,zaznov2022survey}. Early work relied on hand-crafted features, such as order-flow and imbalance measures, combined with classical classifiers~\cite{kercheval2015svm,cont2014orderflow}; the FI-2010 benchmark of Ntakaris et al.~\cite{ntakaris2018} systematized this line of research by providing a common dataset and labeling scheme on which such methods could be compared. Tsantekidis et al.~\cite{tsantekidis2017cbi} then showed that convolutional neural networks could learn predictive features directly from the raw order book, without manual feature engineering, and related work by the same authors applied deep learning to detect indications of forthcoming price changes~\cite{tsantekidis2017eusipco}. On the benchmark, these architectures improved markedly on the classical models at the shortest prediction horizon, convolutional and recurrent models reaching F1 scores of $0.5521$ and $0.6633$, against $0.3588$ for a linear model and $0.4827$ for a multilayer perceptron~\cite{tsantekidis2017cbi,tsantekidis2017eusipco}. However, these early neural models treated the input window largely as a static spatial pattern, or captured temporal structure only over short local scales; they did not model how the state of the book evolves across the whole window. Tran et al.~\cite{tran2021deep} subsequently introduced bilinear interactions between features together with temporal attention, allowing the model to weight some positions in the window more heavily than others; their model, C(TABL), reported an F1 score of $0.7763$. Capturing both the spatial structure across book levels and the temporal evolution of the book within a single architecture remained an open requirement, and it was this combination that DeepLOB was designed to provide.

DeepLOB~\cite{zhang2019deeplob} provides exactly this combination: convolutional blocks extract spatial patterns across book levels and features, an Inception module enriches the representation at each time position, and an LSTM aggregates the resulting sequence over time. It has become the established reference architecture for this task on the FI-2010 benchmark~\cite{ntakaris2018}, reporting an accuracy of $0.8447$ and an F1 score of $0.8340$ at the 10-event horizon under its original evaluation protocol. Three of its architectural choices motivate the present study. First, price and volume features are processed through a shared convolutional pathway, without separate normalization or processing streams, despite representing different aspects of the order book: price levels describe its geometry, whereas volumes reflect the distribution of supply and demand~\cite{gould2013lob,cont2014price,hasbrouck1991measuring,wu2021robust,lucchese2024predictability}. Second, the architecture does not explicitly condition its representation on instantaneous market-state variables, such as the bid--ask spread and order book imbalance (OBI), which provide complementary information about prevailing market conditions~\cite{cont2014price,gould2015queue}. Third, temporal dependencies are aggregated through recurrent processing alone, without an explicit attention mechanism that could identify relationships between non-adjacent positions in the input window.

A further line of work replaces recurrent aggregation with attention altogether. Wallbridge~\cite{wallbridge2020} proposed TransLOB, which substitutes Transformer self-attention for DeepLOB's recurrent layer and reported an F1 score of $0.8866$ at its shortest prediction horizon. Axial-LOB~\cite{kisiel2022axiallob} factorizes attention along the two axes of the book with gated axial attention, an approach TLOB later developed into separate temporal and feature attention. More recently, Berti and Kasneci~\cite{berti2025tlob} introduced TLOB, a Transformer that applies attention separately over the temporal and feature dimensions of the book, reporting an F1 score of $92.81$ at the 100-event horizon on FI-2010 under its own evaluation protocol. These results indicate that attention across both axes of the book is a powerful alternative to recurrent processing, although the figures were obtained under protocols that differ from DeepLOB's and from each other, which complicates direct comparison.

\subsection{Related work}
\label{sec:related}

\textbf{Deep learning for LOB prediction.} Early approaches to LOB forecasting relied on hand-crafted features derived from order flow, book imbalance and mid-price dynamics~\cite{ntakaris2018,cao2009price,cont2014price,xu2019multilevel,cont2023crossimpact}. Subsequent work explored the ability of machine learning architectures to extract predictive information directly from LOB representations~\cite{ntakaris2019features,zhang2021mbo}. On the FI-2010 benchmark, linear and multilayer perceptron models achieved relatively modest F1 scores at the shortest prediction horizon (0.3588 and 0.4827, respectively)~\cite{tsantekidis2017eusipco}, while convolutional and recurrent architectures achieved higher scores of 0.5521 and 0.6633~\cite{tsantekidis2017cbi,tsantekidis2017eusipco}. C(TABL)~\cite{tran2021deep} further incorporated bilinear interactions and temporal attention, reporting an F1 score of 0.7763. DeepLOB~\cite{zhang2019deeplob} subsequently combined convolutional feature extraction with recurrent temporal modeling, reporting an accuracy of 0.8447 and an F1 score of 0.8340 at the 10-event horizon under its original evaluation protocol. Its use of raw order book inputs and joint spatial and temporal feature extraction established an influential reference architecture for subsequent research. At much larger scale, Sirignano and Cont~\cite{sirignano2019universal} find a comparatively stable relation between order-flow history and price formation that transfers across stocks, suggesting that representation and normalization, rather than capacity alone, govern transfer.

\textbf{Attention and Transformers for LOB.} Attention-based architectures have also been investigated as alternatives to recurrent temporal modeling~\cite{makinen2019jumps,guo2023dualstage,arroyo2024survival}. TransLOB~\cite{wallbridge2020}, for example, replaced the recurrent head of DeepLOB with Transformer self-attention~\cite{vaswani2017}, reporting an F1 score of 0.8866 at its shortest prediction horizon. Zhang and Zohren~\cite{zhang2021multihorizon} extend DeepLOB with sequence-to-sequence and attention decoders that forecast a path across horizons. More generally, sparse attention mechanisms restrict the set of positions considered during attention computation, providing an alternative to unrestricted pairwise interactions in sequence models~\cite{correia2019adaptively,kitaev2020reformer,zhou2021informer}. Given the episodic nature of LOB activity, such mechanisms offer a potentially useful way of modeling interactions between selected positions in an input window. The present study investigates this possibility in a specific architectural setting: the insertion of sparse self-attention between the convolutional backbone and recurrent layer of DeepLOB. To our knowledge, this particular integration has not previously been evaluated.

\textbf{Structure-preserving representations.} Recent work has explored alternative representations that retain the structural organization of the order book~\cite{wu2021robust}. TensorLOB~\cite{gu2026tensorlob}, for example, represents LOB observations as a four-way tensor comprising time, side, level and attribute dimensions. It processes this representation through mode-wise contractions, mode-aware normalization and a low-rank tensor classifier. Its motivation is related to that of PVSLOB: both approaches seek to preserve distinctions between economically meaningful components of the order book rather than treating all input features as interchangeable. Their implementations, however, differ. TensorLOB retains the side and level dimensions explicitly throughout the network, whereas PVSLOB separates price, volume and derived features into independently normalized streams before processing them through a Transformer-based trunk and conventional classification head. TensorLOB reports weighted F1, whereas the present study reports Macro-F1; consequently, their reported results are not directly comparable. HLOB~\cite{briola2025hlob} takes a graph-based route to the same problem, filtering dependencies among volume levels through an information-filtering network and a homological convolutional network, whereas PVSLOB preserves structure by separating and independently normalizing price, volume and derived streams. Separation by book side, with shared Siamese encoders for bid and ask, has also been proposed~\cite{yang2025siamese}; PVSLOB instead separates by quantity type.

\textbf{Conditioning and normalization.} Feature-wise Linear Modulation (FiLM)~\cite{perez2018film} provides a general mechanism for conditioning neural network representations on auxiliary information through learned, feature-wise scale and shift transformations. In financial time-series modeling, this offers a way to incorporate market-state information directly into learned representations. A complementary consideration is the normalization of heterogeneous input features~\cite{passalis2019dain}. Bilinear Normalization (BiN), introduced by Tran et al.~\cite{tran2020bin}, standardizes sequences along both temporal and feature dimensions and was developed for bilinear financial time-series architectures. It provides the normalization mechanism adopted in PVSLOB. From a market microstructure perspective, the bid--ask spread and order book imbalance are established indicators of prevailing market conditions~\cite{cont2014price,hasbrouck1991measuring}. Kolm et al.~\cite{kolm2023deepofi} find that simpler networks trained on stationary order-flow imbalance inputs outperform most models trained directly on raw book states, which motivates supplying imbalance explicitly rather than leaving it to be recovered from the book. VGLOB uses these quantities as explicit conditioning inputs, while PVSLOB applies separate normalization to price, volume and derived features. These approaches therefore address different aspects of representation learning: the former incorporates information about the current market state, whereas the latter distinguishes between different types of order book information.

Taken together, these strands of research demonstrate several complementary approaches to extracting predictive information from LOB data, including convolutional and recurrent feature extraction, attention-based temporal modeling, structure-preserving representation and market-state conditioning. However, comparisons across published studies remain difficult because architectural choices are often accompanied by differences in input representations, training procedure and evaluation protocols~\cite{zaznov2022survey}. Benchmarking fifteen deep learning models in a common framework, Prata et al.~\cite{prata2024lobcast} found that performance on FI-2010 drops substantially on more recent data, which is why we treat the present results as a comparison of architectures under a shared protocol rather than as evidence of generalization. Briola et al.~\cite{briola2025deeplob} show that DeepLOB's forecasting power depends on the tick-size and liquidity regime of the stock and that high classification accuracy need not correspond to actionable transactions. This complicates the attribution of performance differences to individual architectural components. The present study addresses this issue through a common DeepLOB-based baseline and a shared evaluation protocol, examining three targeted architectural modifications while retaining the underlying prediction task and benchmark.

\subsection{Main contributions}
\label{sec:contributions}

Mid-price prediction is the task of forecasting the direction of the next movement of the mid-price from the recent history of the order book. The mid-price is the average of the best bid and best ask prices, $m_t = (p^{\mathrm{ask},1}_t + p^{\mathrm{bid},1}_t)/2$. Each example is a window of $T = 100$ consecutive LOB snapshots, and the target is the direction of the mid-price change over the subsequent $k$ events. Let $m_-(t,k)$ denote the average mid-price over the $k$ events preceding the end of the input window, and $m_+(t,k)$ the corresponding average over the subsequent $k$ events. The relative mid-price change is $l = (m_+(t,k) - m_-(t,k))/m_-(t,k)$, and the label is Up if $l \geq 0.002$, Down if $l \leq -0.002$, and Stationary otherwise. The horizon $k$ is a count of LOB events, not of time; we study three horizons, $k \in \{10, 50, 100\}$ events.

This paper investigates three architectural modifications, each targeting one of these design choices. Its contributions are as follows.
\begin{itemize}
\item Three architectures that introduce distinct inductive biases into LOB prediction: stream separation with per-stream normalization (PVSLOB), market-state conditioning through feature-wise linear modulation (VGLOB), and sparse self-attention before recurrent aggregation (SAL). All are evaluated against a common baseline under a shared evaluation protocol.
\item A leakage-controlled evaluation protocol for FI-2010, incorporating an embargoed training--validation split, per-day test windowing, checkpoint selection by validation Macro-F1 and evaluation across three random seeds.
\item A comparison of the predictive performance associated with these architectural choices across three prediction horizons, including a negative result: explicit cross-attention fusion does not improve on concatenation in the evaluated PVSLOB configurations.
\item An analysis of prediction errors showing that the improvements are concentrated in directional reversal errors. These errors may be particularly consequential for directional trading strategies, although their economic significance requires a separate cost-aware evaluation.
\end{itemize}
\subsection{Paper outline}

The results suggest that the relative benefits of these architectural choices depend on the prediction horizon. In particular, market-state conditioning performs most strongly at shorter horizons, while stream separation achieves the highest Macro-F1 at the longest horizon. The remainder of the paper is organized as follows. Section~\ref{sec:methods} describes the baseline and proposed architectures, and Section~\ref{sec:experiments} presents the experimental evaluation.

\section{Methods}
\label{sec:methods}

Terminology is fixed here and used throughout. \emph{The baseline} is our reimplementation of DeepLOB, adapted to the 144-feature input as described in Section~\ref{sec:baseline}. PVSLOB is a single model with two variants, referred to as PVSLOB and PVSLOB (cross-attention), which differ in their fusion stage and in their stopping and weight-averaging rules. VGLOB and SAL are modifications of the baseline backbone.

\subsection{The baseline: DeepLOB}
\label{sec:baseline}

\begin{figure}[tbp]
  \centering
  \includegraphics[width=\columnwidth,height=0.34\textheight,keepaspectratio]{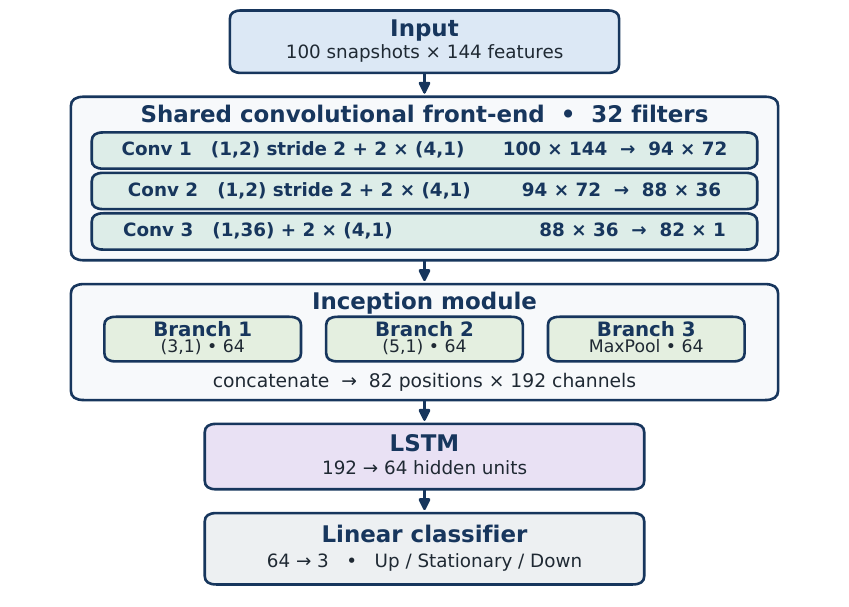}
  \caption{The baseline architecture. Three convolutional blocks reduce the $(100, 144)$ input to an 82-position sequence; an Inception module produces 192 features per position; an LSTM (64 hidden units) and a linear layer produce the class scores.}
  \label{fig:deeplob}
\end{figure}

DeepLOB~\cite{zhang2019deeplob} serves as the baseline architecture in this study. Given a sequence of $T = 100$ consecutive LOB snapshots, the model predicts the probability of three possible mid-price movements: Up, Stationary and Down. As illustrated in Figure~\ref{fig:deeplob}, its architecture comprises three stages. The convolutional front-end applies successive spatial and temporal convolutions, with $(1,2)$ convolutions operating across adjacent feature columns and $(4,1)$ convolutions capturing temporal patterns. Across three convolutional blocks, the feature dimension is reduced from 144 to 1, while the sequence length decreases from 100 to 82. An Inception module~\cite{szegedy2015inception}, comprising three parallel branches with 64 filters each, then generates a 192-dimensional representation at each remaining time position. Finally, a single-layer LSTM~\cite{hochreiter1997lstm} with 64 hidden units aggregates the resulting sequence, and a linear classification layer produces the three output scores.

Two aspects of the convolutional front-end are particularly relevant to the present study. The $(1,2)$ convolutions operate on adjacent feature columns. For the 40 raw book features, each adjacent pair corresponds to a price and its associated volume at a given level. For the remaining 104 derived features, the pairing follows the dataset's column ordering and is inherited from the original convolutional design rather than explicitly defined by an economic relationship. We retain this operation unchanged to preserve the baseline architecture, adapting only the input width and filter count. The baseline uses 32 convolutional filters, twice the original width, to accommodate the wider input representation. VGLOB and SAL retain this same convolutional backbone, allowing their modifications to be evaluated relative to a common reference architecture. The resulting baseline therefore retains the three structural properties motivating this study: shared feature processing, the absence of explicit market-state conditioning and recurrent temporal aggregation.

\subsection{PVSLOB: stream separation}
\label{sec:pvslob}

Price and volume features describe different aspects of the order book. Price levels determine its structure, while associated volumes represent the distribution of available liquidity across those levels. These quantities also exhibit different statistical characteristics: prices tend to vary relatively smoothly within a short observation window, whereas volumes can display substantial variation and concentrated bursts of activity. Processing both through a shared pathway with common normalization may therefore fail to account for their distinct distributions. PVSLOB addresses this consideration by separating the input into distinct feature streams, applying independent normalization to each, and allowing their interactions to be learned through a subsequent shared representation.

The 144 input features are partitioned into three streams: a price stream containing 20 features (the even-indexed raw columns), a volume stream containing 20 features (the odd-indexed raw columns), and a derived-feature stream containing the remaining 104 features. Each stream is processed independently by a Bilinear Normalization layer~\cite{tran2020bin}, which normalizes the representation along both temporal and feature dimensions using two branches with learned scales and shifts, combined through learned weights. The resulting representations are concatenated and projected into a shared hidden dimension of 144, followed by a learned positional encoding. The shared representation is then processed by Transformer layers that alternate attention across the temporal and feature dimensions, with the final pair of layers incorporating a bottleneck. A fully connected classification head maps the flattened representation through dimensions $900 \to 225 \to 56 \to 3$.

The two PVSLOB variants differ in their fusion mechanisms and training configurations, as summarized in Table~\ref{tab:pvslob-versions}. The standard PVSLOB model concatenates the three independently normalized stream representations along the feature dimension. The cross-attention variant instead projects the price and volume streams to 72 dimensions each and the derived stream to 144 dimensions. Bidirectional cross-attention~\cite{vaswani2017} is then applied between the price and volume representations, with residual connections and layer normalization, before the resulting representations are combined with the derived stream. This variant also employs exponential moving average (EMA) weight averaging with a decay of 0.999 and early stopping with a patience of 20 epochs, whereas standard PVSLOB trains for the full 100 epochs without weight averaging. Consequently, the comparison concerns two complete model configurations rather than an isolated comparison of fusion mechanisms, since their stopping and weight-averaging procedures also differ.

\begin{table*}[tbp]
\centering
\small
\begin{tabularx}{0.86\textwidth}{@{}l >{\raggedright\arraybackslash}X >{\raggedright\arraybackslash}X@{}}
\toprule
& \textbf{PVSLOB} & \textbf{PVSLOB (cross-attention)} \\
\midrule
Fusion & Concatenation of BiN outputs & Projections + cross-attention, derived added \\
Cross-attention & None & Bidirectional price $\leftrightarrow$ volume \\
Weight averaging & None & EMA, decay $0.999$ \\
Training length & 100 epochs, fixed & Early stop, patience 20 \\
\bottomrule
\end{tabularx}
\caption{The two PVSLOB variants. The streams, BiN layers, trunk, head and optimizer are identical; only the fusion stage, the stopping rule and the weight averaging differ.}
\label{tab:pvslob-versions}
\end{table*}

\begin{figure}[tbp]
  \centering
  \includegraphics[width=\columnwidth,height=0.34\textheight,keepaspectratio]{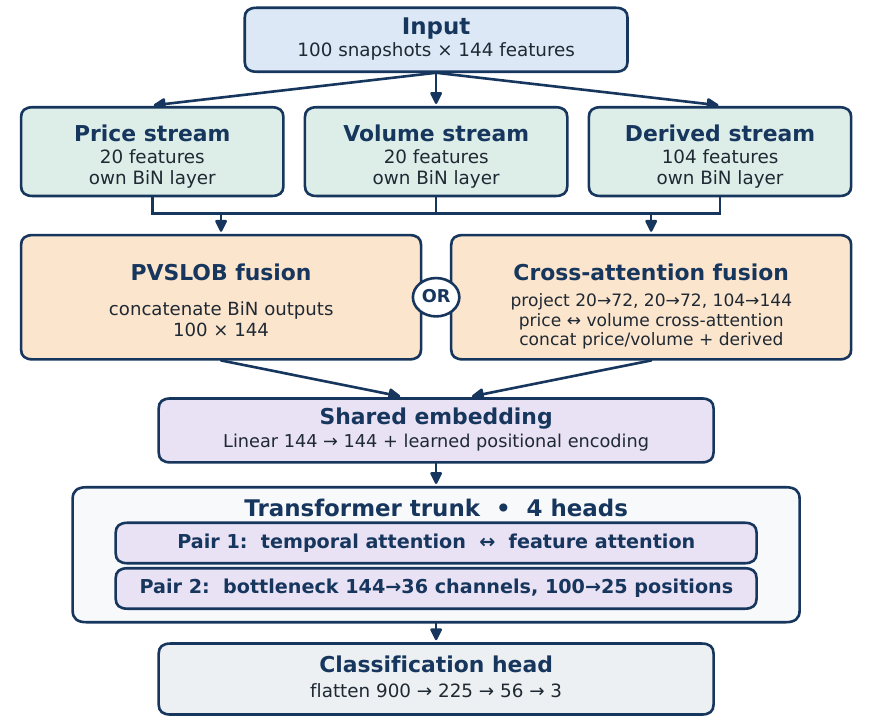}
  \caption{PVSLOB architecture. The input is split into price, volume and derived streams, each with its own BiN layer; the fused representation passes through Transformer layers alternating attention over the time and feature axes, followed by a fully connected head.}
  \label{fig:pvslob}
\end{figure}

\subsection{VGLOB: market-state conditioning}
\label{sec:vglob}

\begin{figure}[tbp]
  \centering
  \includegraphics[width=\columnwidth,height=0.34\textheight,keepaspectratio]{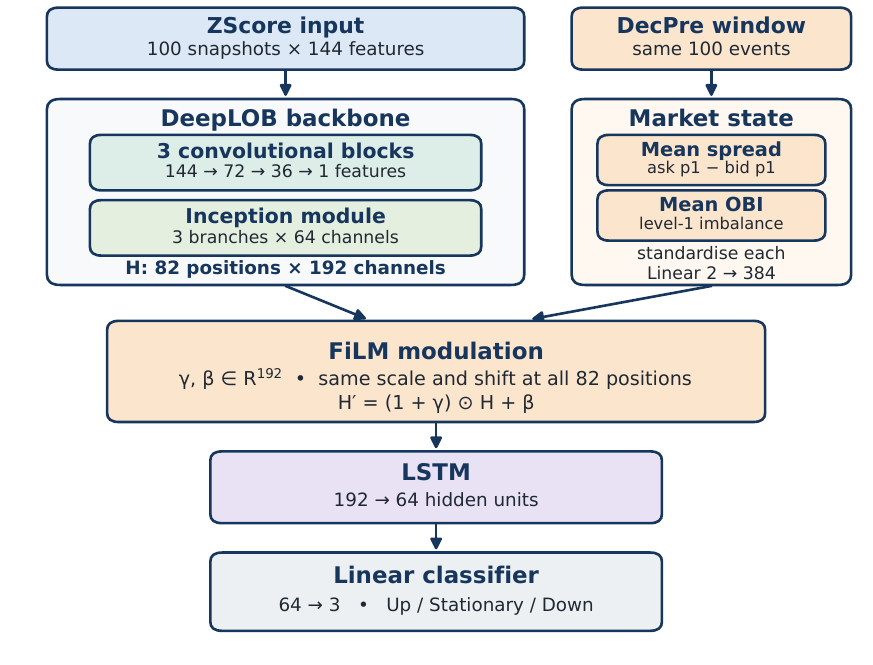}
  \caption{VGLOB architecture. The baseline backbone produces a 192-dimensional representation per timestep; a FiLM gate computed from the window's mean spread and imbalance applies per-channel scale and shift parameters before the LSTM.}
  \label{fig:vglob}
\end{figure}

VGLOB addresses the second structural property identified above: the absence of explicit market-state conditioning in the baseline. The information contained in a given LOB configuration may depend on the prevailing market conditions. For example, an increase in bid-side volume may have different implications depending on the prevailing spread and the balance between bid- and ask-side liquidity. The micro-price of Stoikov~\cite{stoikov2018microprice} is likewise a function of spread and imbalance. VGLOB incorporates these market-state variables into the learned representation through Feature-wise Linear Modulation (FiLM)~\cite{perez2018film}, as illustrated in Figure~\ref{fig:vglob}.

The conditioning variables comprise the mean level-1 bid--ask spread and mean level-1 order book imbalance over the 100-event input window. Order book imbalance is defined as $o = (\mathrm{bid}\,v_1 - \mathrm{ask}\,v_1)/(\mathrm{bid}\,v_1 + \mathrm{ask}\,v_1)$. Both quantities are computed from the DecPre representation rather than the ZScore features supplied to the backbone. This distinction is necessary because column-wise ZScore standardization removes the original price scale and can produce negative or near-zero standardized volume values, making the resulting quantities unsuitable for calculating economically meaningful spread and imbalance statistics. In the DecPre representation, prices retain their original scale and volumes remain positive, allowing both variables to retain their intended market interpretation. Each statistic is standardized separately using its training-set mean and standard deviation, with the same constants applied to validation and test observations. The two statistics are not jointly normalized, thereby preserving their individual magnitudes as conditioning inputs.

The two standardized statistics are passed through a linear layer that produces 192 scale parameters ($\gamma$) and 192 shift parameters ($\beta$), corresponding to the channels of the Inception representation. These parameters are applied identically at each temporal position, yielding the modulated representation $\mathbf{H}' = (1 + \gamma) \odot \mathbf{H} + \beta$. The residual parameterization, in which the scale is expressed as $1 + \gamma$, allows the modulation to begin near the identity transformation and subsequently adapt during training~\cite{perez2018film}. The conditioned sequence is then passed through the same LSTM and classification head as the baseline. The conditioning mechanism therefore introduces explicit information about the prevailing market state without changing the downstream recurrent architecture.

\subsection{SAL: sparse attention}
\label{sec:sal}

SAL addresses the third structural property identified above: the exclusive reliance on recurrent temporal aggregation in the baseline. LOB activity is characterized by periods of concentrated order flow interspersed with relatively quiet intervals. Recurrent architectures process the input sequence successively, whereas self-attention provides a mechanism for modeling interactions between different temporal positions directly. SAL introduces sparse self-attention between the convolutional backbone and the LSTM, allowing each position to aggregate information selectively from other positions in the sequence. Restricting attention to a subset of positions provides a structured alternative to unrestricted attention and may reduce the influence of less informative interactions.

The convolutional backbone produces a sequence of 82 positions, each represented by 192 features. SAL applies two multi-head sparse self-attention layers~\cite{vaswani2017}, each comprising four attention heads. Within each head, a top-$k$ masking operation retains the 20 largest attention scores for each query position, setting the remaining scores to $-\infty$ before softmax normalization~\cite{correia2019adaptively,kitaev2020reformer,zhou2021informer}. Each position therefore attends to at most 20 of the 82 available positions. Attention is not causally masked. Each layer comprises the attention operation and an output projection, followed by a residual connection and layer normalization. No feed-forward sublayer or additional positional encoding is used; temporal ordering is represented through the backbone features and the subsequent recurrent layer. The resulting sequence is passed in full to an LSTM with 64 hidden units, and the final hidden representation is passed through dropout with a rate of 0.1 before classification into the three output classes.

\begin{figure}[tbp]
  \centering
  \includegraphics[width=\columnwidth,height=0.34\textheight,keepaspectratio]{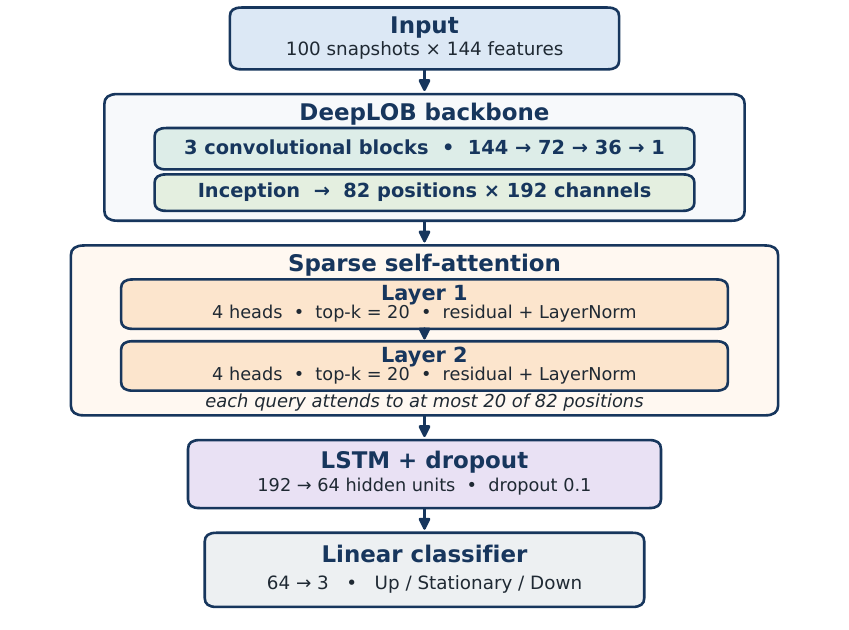}
  \caption{SAL architecture. Two layers of multi-head sparse self-attention (4 heads, top-$k = 20$) are applied to the backbone's 82-position sequence before the LSTM.}
  \label{fig:sal}
\end{figure}

\section{Experiments}
\label{sec:experiments}

\subsection{Data and labeling}
\label{sec:data}

We use the FI-2010 NoAuction benchmark~\cite{ntakaris2018}, which comprises ten trading days of limit order book data for five Finnish stocks. Each input consists of a window of $T = 100$ consecutive snapshots, represented by 144 features: 40 raw order book features and 104 derived features. The 40 raw features comprise ten order book levels, with four features per level, ordered as ask price, ask volume, bid price and bid volume. The first four columns therefore correspond to the best bid and ask (level 1). We use the ZScore-normalized version of the dataset throughout. The classification labels are taken directly from the benchmark, following the definition of the prediction task given in Section~\ref{sec:contributions}. For the results reported in this study, F1 denotes Macro-F1, the unweighted mean of the three per-class F1 scores, and differences between scores are given in percentage points (pp).

Training uses the benchmark's seven-day training file (days 1--7): the first 80\% of its windows form the training set and the last 20\% the validation set, separated by an embargo~\cite{lopezdeprado2018} of 100 windows so that no validation window's label can look into a training window (99 windows for PVSLOB, whose windowing differs by one window). Testing uses the three single-day test files (days 8, 9 and 10), windowed per day so that no window crosses a day boundary: 139{,}290 test windows at every horizon.

The class composition of the test set depends strongly on the horizon. At $k = 10$, 98{,}534 of the 139{,}290 windows (71\%) are Stationary (Up 21{,}054; Down 19{,}702). At $k = 50$ the counts are Up 38{,}324, Stationary 65{,}969, Down 34{,}997, and at $k = 100$ the classes are nearly balanced (Up 47{,}835; Stationary 48{,}023; Down 43{,}432). Scores increase with the prediction horizon for all models, consistent with observations in previous studies~\cite{lucchese2024predictability}. One possible explanation is that averaging the mid-price over longer horizons reduces the influence of short-term microstructure noise, resulting in more persistent directional labels. At shorter horizons, such as $k = 10$, the classification is more sensitive to individual order book events. Consequently, the increase in predictive performance with horizon should be interpreted in the context of the labeling scheme rather than as evidence that longer-horizon prediction is inherently easier or more economically valuable.

\subsection{Training protocol}
\label{sec:training}

All models are trained using the ZScore-normalized features, with experiments conducted at three prediction horizons and across three random seeds (42, 1 and 2). Reported results are presented as the mean and standard deviation across the three runs. For each run, the checkpoint achieving the highest validation Macro-F1 is selected for final evaluation on the test set. Table~\ref{tab:hyper} gives the per-model hyperparameters.

DeepLOB, VGLOB and SAL employ a cosine learning-rate schedule over a maximum of 100 epochs, with the learning rate decreasing to 1\% of its initial value: $\eta_t = \eta_{\min} + \tfrac{1}{2}(\eta_0 - \eta_{\min}) \left(1 + \cos\left(\pi t / T_{\max}\right)\right)$ with $T_{\max} = 100$ epochs and $\eta_{\min} = 0.01\,\eta_0$. Early stopping is based on validation Macro-F1. In contrast, both PVSLOB variants use a constant learning rate throughout training.

The original DeepLOB implementation uses a constant learning rate, trains for a fixed number of epochs and selects checkpoints based on validation loss. The present study adopts a different evaluation protocol, incorporating cosine learning-rate scheduling where applicable, checkpoint selection based on validation Macro-F1, an embargo between training and validation windows, per-day test windowing and evaluation across three random seeds. These choices establish a common evaluation framework for the models considered in this study.

\begin{table}[tbp]
\centering
\footnotesize\setlength{\tabcolsep}{3pt}
\begin{tabularx}{\columnwidth}{@{}>{\raggedright\arraybackslash}X c c c c@{}}
\toprule
Model & LR & Batch & Schedule & Early stop \\
\midrule
DeepLOB (baseline) & $10^{-2}$ & 64 & Cosine & patience 10 \\
VGLOB & $10^{-2}$ & 64 & Cosine & patience 100 \\
SAL & $3 \times 10^{-3}$ & 64 & Cosine & patience 10 \\
PVSLOB & $10^{-4}$ & 256 & None & none \\
PVSLOB (cross-attention) & $10^{-4}$ & 256 & None & patience 20 \\
\bottomrule
\end{tabularx}
\caption{Model-specific training configurations. All models use Adam~\cite{kingma2015adam} optimization ($\epsilon = 10^{-8}$, weight decay $10^{-4}$), gradient clipping at 1.0 and checkpoint selection based on validation Macro-F1. The cross-attention variant additionally employs exponential moving averaging of model weights, with a decay factor of $0.999$. Training configurations differ across models, as discussed in Section~\ref{sec:discussion}.}
\label{tab:hyper}
\end{table}

\subsection{Results}
\label{sec:results}

Table~\ref{tab:main} presents the test results for all models across the three prediction horizons. All four proposed configurations outperform the baseline at each horizon. At $k = 100$, the ranking of the models by validation Macro-F1 is consistent with their ranking on the test set: PVSLOB achieves the highest score, followed by VGLOB, SAL and the baseline. Test scores are also higher than validation scores across all models. However, because the validation set is drawn from the final segment of the training period rather than from an independent test period, these differences should not be interpreted as direct evidence of improved generalization. We therefore report the observed gap without attributing it to a particular cause.

\begin{table*}[tbp]
\centering
\small
\begin{tabular}{l l c c c}
\toprule
Horizon & Model & Accuracy (\%) & Macro-F1 (\%) & $\Delta$F1 (pp) \\
\midrule
\multirow{5}{*}{$k=10$}
 & DeepLOB (baseline) & $87.03 \pm 1.20$ & $77.74 \pm 1.36$ & -- \\
 & VGLOB & $88.51 \pm 0.45$ & $\mathbf{81.38 \pm 0.52}$ & $+3.64$ \\
 & SAL & $87.89 \pm 0.28$ & $79.74 \pm 0.39$ & $+2.00$ \\
 & PVSLOB & $88.31 \pm 0.27$ & $81.35 \pm 0.21$ & $+3.61$ \\
 & PVSLOB (cross-attention) & $87.56 \pm 0.38$ & $80.56 \pm 0.44$ & $+2.82$ \\
\midrule
\multirow{5}{*}{$k=50$}
 & DeepLOB (baseline) & $88.47 \pm 0.62$ & $87.43 \pm 0.71$ & -- \\
 & VGLOB & $91.51 \pm 0.24$ & $\mathbf{90.91 \pm 0.19}$ & $+3.48$ \\
 & SAL & $90.70 \pm 0.64$ & $90.00 \pm 0.88$ & $+2.57$ \\
 & PVSLOB & $89.88 \pm 0.13$ & $89.38 \pm 0.15$ & $+1.95$ \\
 & PVSLOB (cross-attention) & $88.64 \pm 0.29$ & $88.15 \pm 0.34$ & $+0.72$ \\
\midrule
\multirow{5}{*}{$k=100$}
 & DeepLOB (baseline) & $89.21 \pm 0.80$ & $89.18 \pm 0.94$ & -- \\
 & VGLOB & $91.16 \pm 0.23$ & $91.14 \pm 0.27$ & $+1.96$ \\
 & SAL & $90.50 \pm 0.75$ & $90.48 \pm 0.90$ & $+1.30$ \\
 & PVSLOB & $\mathbf{92.40 \pm 0.11}$ & $\mathbf{92.41 \pm 0.12}$ & $+3.23$ \\
 & PVSLOB (cross-attention) & $91.56 \pm 0.11$ & $91.57 \pm 0.12$ & $+2.39$ \\
\bottomrule
\end{tabular}
\caption{Test accuracy and Macro-F1 on the FI-2010 NoAuction benchmark (7-day train, 3-day test, 139{,}290 windows), mean $\pm$ std over three seeds. $\Delta$F1 is the difference in Macro-F1 from the baseline at the same horizon.}
\label{tab:main}
\end{table*}

Model rankings vary across prediction horizons. At $k = 10$, VGLOB and PVSLOB achieve nearly identical Macro-F1 scores ($81.38 \pm 0.52$ and $81.35 \pm 0.21$, respectively). At $k = 50$, VGLOB achieves the highest score ($90.91 \pm 0.19$). At $k = 100$, PVSLOB achieves the highest Macro-F1 ($92.41 \pm 0.12$), followed by its cross-attention variant ($91.57 \pm 0.12$), VGLOB ($91.14 \pm 0.27$) and SAL ($90.48 \pm 0.90$).

PVSLOB also exhibits relatively low variability across random seeds, with a standard deviation of $0.15$ percentage points at $k = 50$. At $k = 100$, both PVSLOB variants have a standard deviation of $0.12$ percentage points. SAL exhibits greater variability at this horizon ($0.90$ percentage points), comparable to that of the baseline ($0.94$ percentage points).

The comparison between the two PVSLOB variants is consistent across all three horizons. The cross-attention variant achieves lower Macro-F1 than the concatenation-based model, with differences of $0.79$, $1.23$ and $0.84$ percentage points at $k = 10$, $50$ and $100$, respectively. These results provide no evidence that the additional cross-attention fusion stage improves performance under the experimental conditions considered.

Direct comparison with previously published results requires caution. The baseline scores obtained here are lower than those reported for DeepLOB and TransLOB (F1 scores of $0.8340$ and $0.8866$, respectively). However, these published results were obtained under different experimental protocols, including different input configurations, train--test arrangements and F1 averaging: the published figures are support-weighted, whereas the present study reports Macro-F1. The baseline in this study uses 144 input features, an embargoed validation split, per-day test windowing, checkpoint selection based on validation Macro-F1 and averaging across three random seeds. Consequently, the reported figures are not directly comparable. Our conclusions are therefore based on comparisons between models evaluated under the common experimental framework described in Section~\ref{sec:training}.

\subsubsection{Per-class results}

\begin{figure}[tbp]
\centering
\includegraphics[width=\columnwidth,height=0.26\textheight,keepaspectratio]{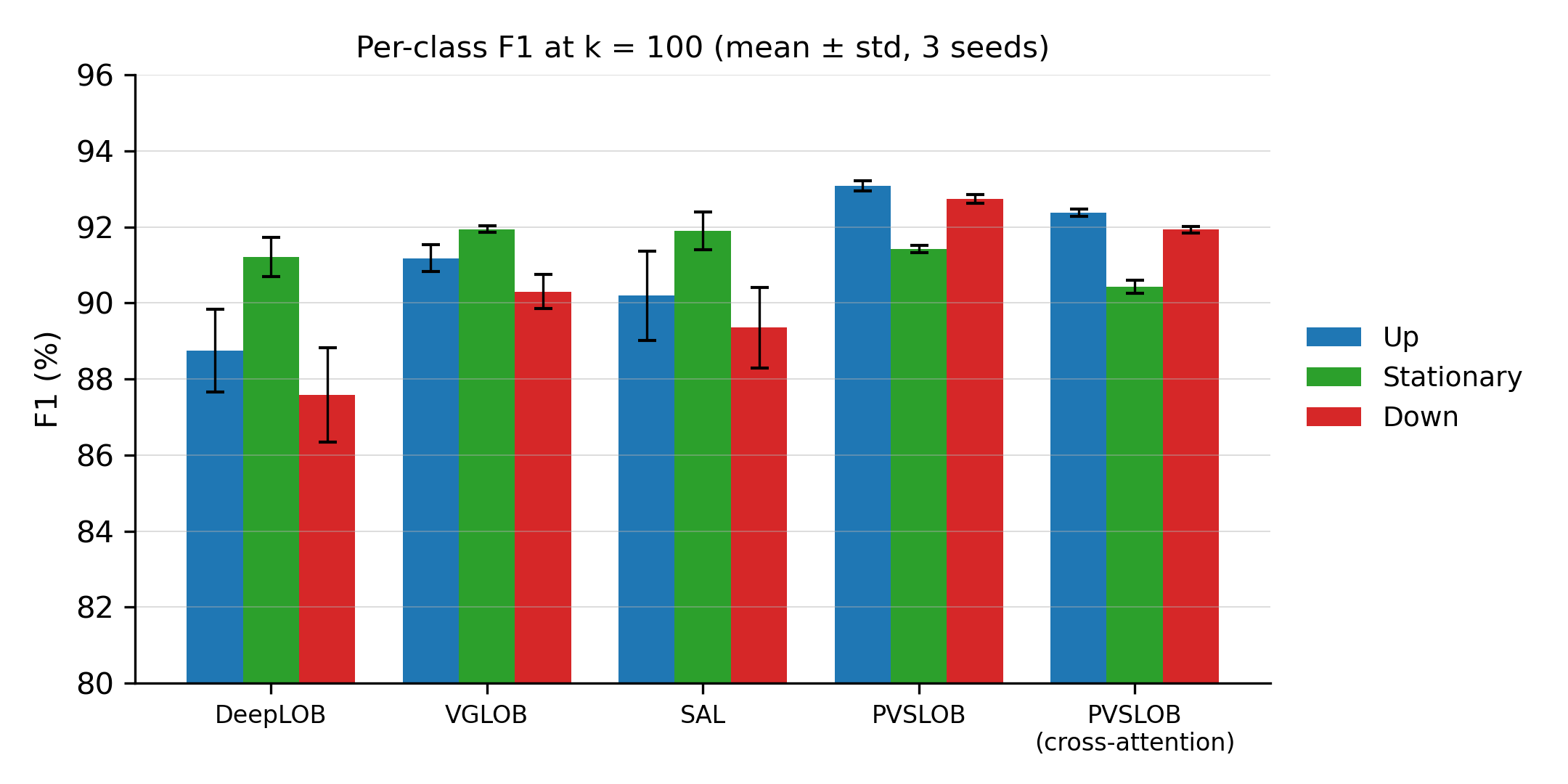}
\caption{Per-class F1 (\%) at $k = 100$, mean $\pm$ std over three seeds. Blue: Up; green: Stationary; red: Down. PVSLOB (fourth group) is the only model with both directional classes above $92$.}
\label{fig:perclass}
\end{figure}

Figure~\ref{fig:perclass} presents the per-class F1 scores at $k = 100$. PVSLOB exhibits the most balanced performance across classes, with its lowest score (Stationary: $91.41$) $1.67$ percentage points below its highest (Up: $93.08$). It is also the only configuration, alongside its cross-attention variant, for which both directional classes achieve higher F1 scores than the Stationary class. Furthermore, PVSLOB achieves the highest F1 scores for both directional classes among the models evaluated. At $k = 10$ the pattern differs for every model: Stationary F1 is around $93$ while the two directional classes lie between $70$ and $76$, consistent with the class composition reported in Section~\ref{sec:data}: at the shortest horizon the Macro-F1 is bounded almost entirely by directional errors, and accuracy, which is dominated by the Stationary majority, is correspondingly uninformative.

\subsubsection{Training behavior and error structure}

The error counts at $k = 100$, obtained from seed 42, provide further insight into the differences between the models. Relative to the baseline, PVSLOB reduces Up-to-Down errors from 3{,}434 to 1{,}114 and Down-to-Up errors from 2{,}456 to 1{,}354. Combined, these directional reversal errors decrease from 5{,}890 to 2{,}468, a reduction of approximately 58\%. The largest remaining error categories for PVSLOB involve Stationary observations classified as directional: 2{,}573 are predicted as Up and 2{,}252 as Down. VGLOB and SAL also reduce directional reversals relative to the baseline, with 4{,}766 and 4{,}728 such errors, respectively.

\begin{figure*}[tbp]
\centering
\begin{subfigure}[b]{0.56\textwidth}
\includegraphics[width=\linewidth,height=0.27\textheight,keepaspectratio]{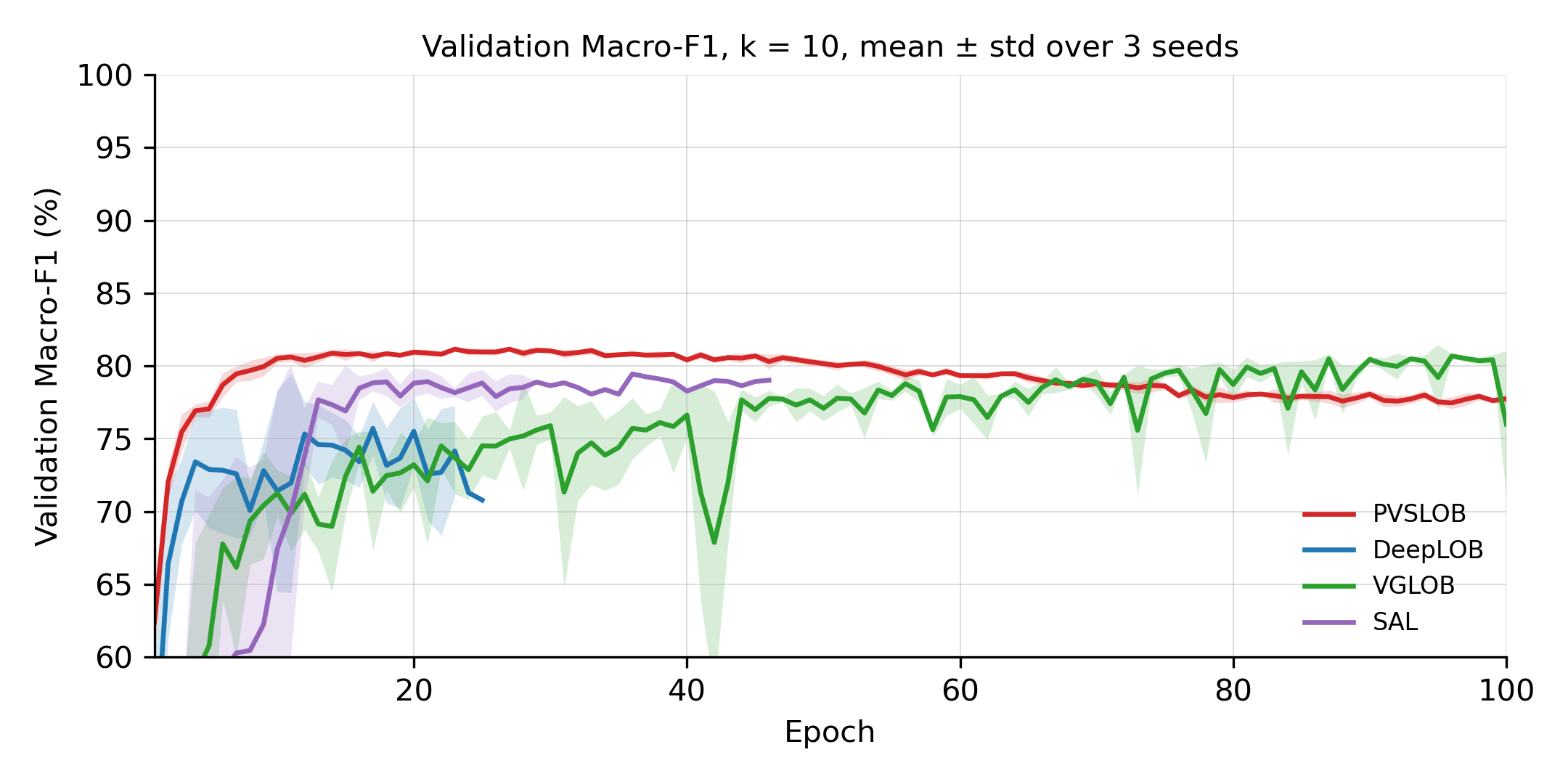}
\caption{$k = 10$}
\label{fig:panel-k10}
\end{subfigure}

\begin{subfigure}[b]{0.56\textwidth}
\includegraphics[width=\linewidth,height=0.27\textheight,keepaspectratio]{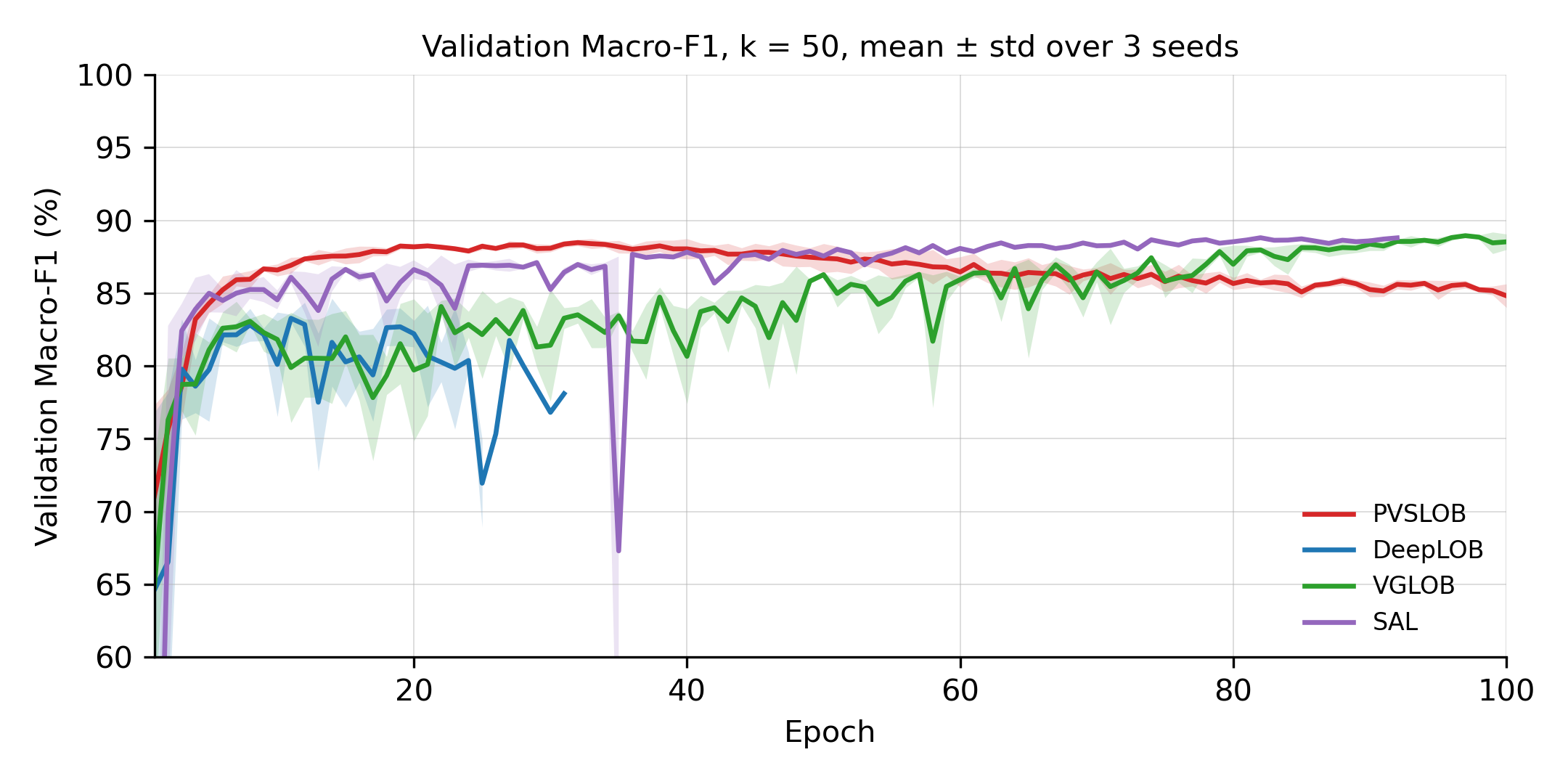}
\caption{$k = 50$}
\label{fig:panel-k50}
\end{subfigure}

\begin{subfigure}[b]{0.56\textwidth}
\includegraphics[width=\linewidth,height=0.27\textheight,keepaspectratio]{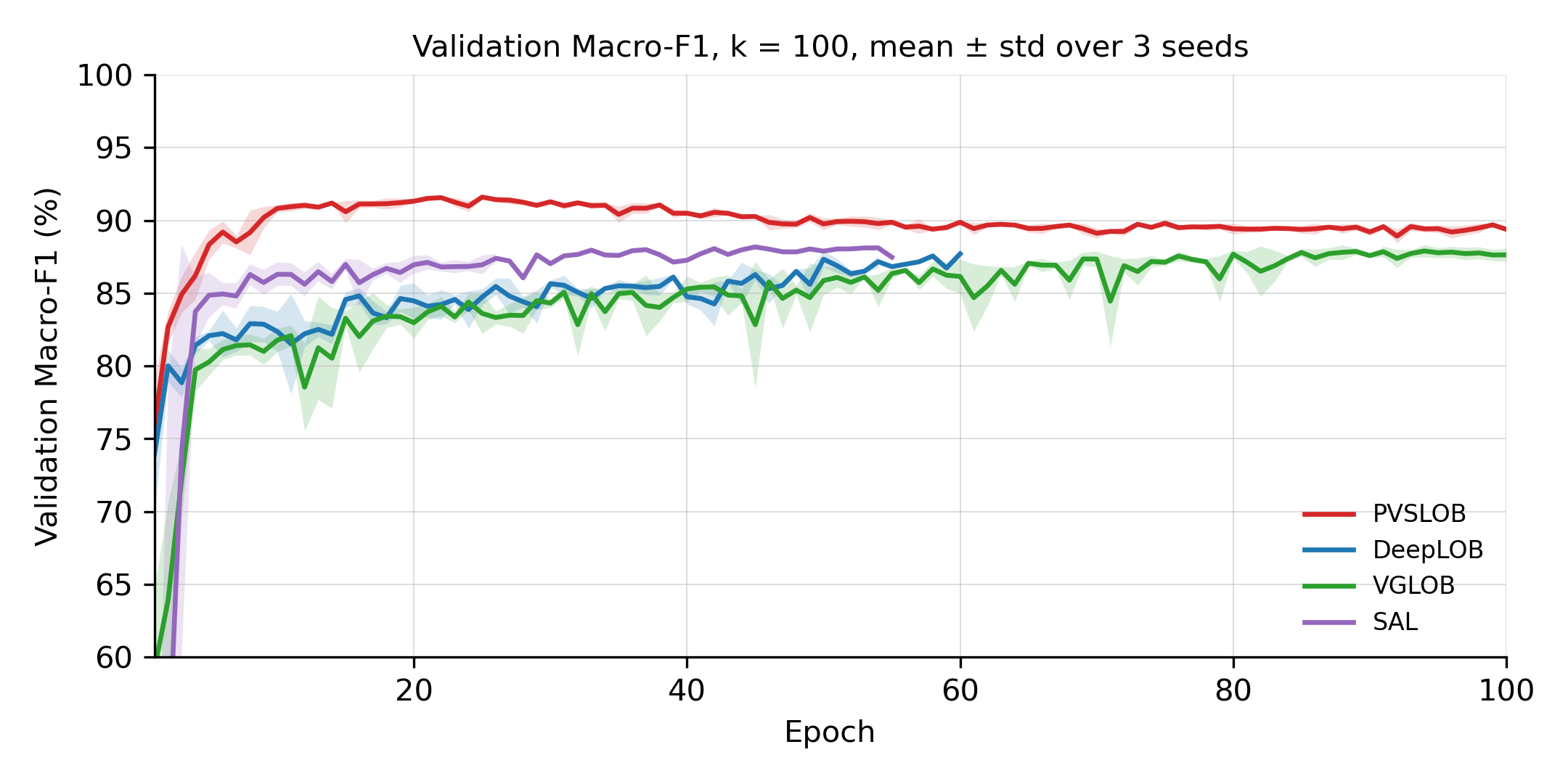}
\caption{$k = 100$}
\label{fig:panel-k100}
\end{subfigure}
\caption{Validation Macro-F1 against epoch, mean $\pm$ one standard deviation over three seeds, for PVSLOB (red), DeepLOB (blue), VGLOB (green) and SAL (purple). Curves end where early stopping terminated the runs.}
\label{fig:panel}
\end{figure*}

Figure~\ref{fig:panel} shows the validation Macro-F1 trajectories across the three prediction horizons. PVSLOB separates from the other models within the first few epochs at all horizons. At $k = 100$, its best checkpoints occur between epochs 21 and 27 across the three seeds, after which validation performance gradually declines. This behavior highlights the importance of checkpoint selection for PVSLOB. In contrast, VGLOB continues to improve over a longer training period, reaching its best checkpoints at epochs 88--94 at $k = 100$. The baseline converges earlier, with its best checkpoints at $k = 10$ occurring between epochs 12 and 15; the patience-10 stopping criterion terminates these runs between epochs 22 and 25.

\subsection{Discussion}
\label{sec:discussion}

The horizon-dependent ranking admits several possible interpretations, which we state as hypotheses rather than established mechanisms, since the experiments do not include the ablations needed to test them directly.

The pattern at short horizons is consistent with the hypothesis that conditioning on the instantaneous state of the book is particularly useful for near-term prediction. At $k = 10$, the label is sensitive to relatively small changes in the best bid and ask, making the current spread and imbalance potentially informative. VGLOB is the only model that receives these two variables as explicit conditioning inputs, and it achieves the highest mean Macro-F1 at $k = 10$ and $k = 50$, although its performance at the shortest horizon is effectively level with PVSLOB. At $k = 100$, PVSLOB achieves the highest score. This is consistent with a different hypothesis: preserving the separate statistical structure of prices and volumes through stream-specific normalization may become more useful when the prediction horizon reflects order flow accumulated over a longer sequence.

SAL also improves on the baseline at every horizon. This is consistent with sparse attention providing a complementary mechanism for identifying relationships between temporally separated positions in the book. However, its performance is less stable across seeds, particularly at $k = 100$, and the present experiments do not establish whether the improvement arises from sparsity itself or from the additional attention layers. Similarly, the cross-attention variant does not improve on concatenation at any horizon. One possible explanation is that the Transformer trunk already learns sufficiently effective interactions between the separately normalized streams, making an additional explicit fusion stage unnecessary. These interpretations remain hypotheses pending targeted ablations.

An important qualification concerns the training protocol. Each model was trained using its own reference recipe, with differences in learning rate, batch size, scheduling and stopping criteria. Consequently, the improvements reported here are comparisons between complete model configurations under the chosen training procedures, rather than controlled estimates of the architectural contributions in isolation. In particular, PVSLOB reaches its best validation checkpoints relatively early, whereas VGLOB continues improving later in training. A matched-recipe comparison, with a common hyperparameter search budget for all models, including the baseline, would be needed to establish whether the observed ranking persists under equivalent optimization conditions.

The experiments suggest three immediate directions for further investigation. First, FiLM conditioning could be tested using shuffled, zeroed, spread-only and imbalance-only inputs. Second, a PVSLOB control with a shared BiN layer and no stream separation would help isolate the contribution of the separate normalization pathways. Third, a sensitivity analysis over SAL's top-$k$ parameter would establish how its sparsity restriction affects predictive performance. Together with matched-recipe retraining and evaluation on additional datasets~\cite{huang2011lobster}, these experiments would help distinguish the architectural effects suggested by the present results from effects attributable to optimization choices or benchmark-specific characteristics.

\subsection{Data and reproducibility}

All results are computed from the public FI-2010 NoAuction release, using its ZScore-normalized features and precomputed labels without further preprocessing. Every run uses a fixed seed (42, 1 or 2) with deterministic CuDNN settings; the configuration, best epoch, validation score and full test report of every run are recorded in its result file, and the figures and tables in this paper are generated from those files. The exact split (first 80\% of the seven-day training file for training, last 20\% for validation, embargo 100 windows, 99 for PVSLOB; test days 8--10 windowed per day) is specified in Section~\ref{sec:data} and is sufficient to reproduce the evaluation.

\textbf{Code availability.} The final code for all five model configurations evaluated in this paper---the DeepLOB baseline, PVSLOB, PVSLOB (cross-attention), VGLOB and SAL---is available at \url{https://github.com/SreramanM/paper_beyond_deeplob}. 

\section{Conclusion}
\label{sec:conclusion}

We proposed three novel architectures for limit order book mid-price direction prediction, each modifying the DeepLOB baseline in a different way: PVSLOB separates the input into price, volume and derived streams with independent normalization, VGLOB conditions the representation on the market state through feature-wise linear modulation (FiLM), and SAL inserts sparse self-attention before recurrent aggregation. Evaluated under a common protocol on the FI-2010 NoAuction benchmark, all three improve on the baseline at every prediction horizon studied.

The gains in Macro-F1 over the DeepLOB baseline, whose scores are 77.74, 87.43 and 89.18 at $k = 10$, 50 and 100 respectively, are as follows. At $k = 10$, VGLOB improves on the baseline by 3.64 pp and PVSLOB by 3.61 pp, followed by PVSLOB (cross-attention) at 2.82 pp and SAL at 2.00 pp. At $k = 50$, VGLOB gains 3.48 pp, SAL 2.57 pp, PVSLOB 1.95 pp and PVSLOB (cross-attention) 0.72 pp. At $k = 100$, PVSLOB gains 3.23 pp, PVSLOB (cross-attention) 2.39 pp, VGLOB 1.96 pp and SAL 1.30 pp. Every proposed model improves on the baseline at every horizon, with the largest gains at the shortest horizon for VGLOB and at the longest horizon for PVSLOB.

The findings should be interpreted in light of the study's scope. The models were trained using different reference training recipes, the evaluation was restricted to a single historical benchmark, and no cost-aware trading simulation was conducted. Accordingly, the results establish comparative performance under the experimental conditions considered, rather than the general superiority of any architecture or its economic value. Matched-recipe comparisons, targeted architectural ablations, evaluation on additional markets and periods, and cost-aware backtesting are natural next steps~\cite{cartea2018signals}.

More broadly, the results highlight the importance of treating the representation of the limit order book as an architectural consideration in its own right. Separating quantities with different statistical properties and conditioning representations on the current market state offer two complementary approaches to improving short-horizon price prediction. Determining how consistently these approaches transfer across datasets and trading environments remains an important direction for future research. In future work, we intend to investigate the feasibility of deep-learning trading strategies based on the proposed models, testing whether their predictive improvements translate into viable performance once transaction costs, bid--ask spreads and execution constraints are taken into account.

\section*{Acknowledgments}

I would like to thank Vanio Markov and David Novak for their helpful discussions. The views expressed in this article are those of the authors and do not represent the views of Wells Fargo. This article is for informational purposes only. Nothing contained in this article should be construed as investment advice. Wells Fargo makes no express or implied warranties and expressly disclaims all legal, tax, and accounting implications related to this article.

\section*{Declaration of generative AI use}

During the preparation of this manuscript, the author used Muse (Meta), a generative AI assistant, to assist with language editing and polishing, \LaTeX{} formatting, and the preparation of the architecture diagrams, in order to improve the readability and presentation of the work. The tool was not used to generate data, results, or scientific conclusions. The originality and accuracy of the content, including all references, have been confirmed by the author, who has checked the terms of use of the tool and takes full responsibility for the integrity of the manuscript.

\end{document}